# Tabular Foundation Models Across Data Regimes: A Multi-Dimensional Comparison with Traditional Learners

Srivarsha Inkollu[1], I. Sreedhar[2], and A. Arjuna Rao[3]

[1]Data Scientist, American Express | inkollu.srivarsha@aexp.com
[2]Professor, BITS Pilani, Hyderabad Campus | isreedhar@hyderabad.bits-pilani.ac.in
[3]Professor & Principal, Miracle Educational Society Group of Institutions | aarao@miracleeducationalsociety.com

Abstract—Tabular foundation models (TFMs) leverage patterns acquired during pretraining to make predictions from small labelled contexts, but their relative value may change as task-specific training data accumulate. This study examines that relationship through a two-stage benchmark and a multi-dimensional assessment of predictive performance, calibration, memory use, and inference latency. The results show that TabPFN-v2 has its clearest predictive advantage when labelled data are scarce. Although it achieves the highest aggregate ROC-AUC across the evaluated training sizes, its advantage over the best-performing conventional baseline contracts overall as training-set size increases, with the aggregate performance gap narrowing by approximately 75% from the smallest to the full-data setting. The multi-dimensional results also expose trade-offs that a single predictive metric cannot capture: TabPFN-v2 has higher memory requirements and inference latency than conventional learners, while calibration rankings vary across training sizes. A label-permutation control reduces predictive performance to near chance, supporting the role of informative feature-label associations in the supplied context. To address the limitations of single-score comparisons and fragmented evaluation across data efficiency, reliability, and deployment cost, we introduce Tabular-Gauge-Benchmark, an open-source evaluation suite that unifies controlled learning-curve and stability analysis with calibration and memory/inference profiling. This workflow helps modellers and practitioners identify where each model adds value and whether its operational trade-offs fit a deployment setting.

## I. INTRODUCTION

Tabular data underpin prediction in finance, healthcare, business analytics, public services, and scientific research. In these settings, labels are often costly to obtain: they may require expert review, arrive slowly, or reflect rare events. At the same time, tabular features can have heterogeneous meanings, scales, distributions, and missingness patterns. A model that performs well only after seeing a large labelled sample may therefore be difficult to deploy in precisely those settings where predictive support is most valuable.

Gradient-boosted decision trees (GBDTs), including XGBoost [1], LightGBM [2], and CatBoost [3], remain strong general-purpose methods for tabular prediction. Empirical comparisons have shown that tree-based methods are highly competitive on typical tabular tasks and often outperform conventional deep-learning approaches [4]. Multilayer perceptrons (MLPs) provide a neural baseline, but conventional learners are usually fitted separately for each task. Their performance consequently depends on the labelled examples available, preprocessing decisions, and hyperparameter optimization (HPO). A credible comparison of newer approaches should therefore include tuned conventional baselines rather than default implementations.

Tabular foundation models (TFMs) introduce a different learning paradigm. They acquire priors or representations across collections of tabular tasks during pretraining and condition predictions on labelled examples supplied as context at inference time. TabPFN is a prominent table-native example of this in-context learning approach [5], [6]. Recent work has expanded the design space: ConTextTab explores semantic-aware tabular in-context learning [7], TabICL targets larger in-context datasets [8], and TabDPT investigates retrieval and self-supervised pretraining on real tabular data [9]. Broader benchmark efforts such as TabArena have increased interest in these models while also showing that conventional ensembles remain competitive [10].

The practical question is not simply whether a TFM can achieve a high score on one benchmark. It is whether pretraining provides a larger advantage when task labels are scarce, how that advantage changes as more labels become available, whether the pattern is consistent across datasets, and what additional calibration and computational costs accompany it. A single full-data comparison can hide the regime in which a pretrained model is most useful. Conversely, a single low-data comparison cannot establish how quickly conventional learners catch up. Aggregate averages can further conceal tasks on which the relative ranking changes early or does not change within the evaluated data range.

The central hypothesis of this study is that the relative predictive advantage of a TFM is largest in the few-shot regime and contracts overall as task-specific training data increase, because conventional learners can fit the target task more effectively as additional labels become available. We do not assume that the gap narrows monotonically at every intermediate training size or that a universal crossover threshold exists. We examine three related questions: (1) how does the predictive gap evolve with training-set size; (2) how much does the crossover behaviour vary across datasets and repeated training subsamples; and (3) does the few-shot advantage depend on the feature-label relationship supplied in the in-context examples? We also evaluate calibration and operational cost because the model with the highest ranking performance is not necessarily the most appropriate choice for every deployment setting.

To answer these questions, the study uses two linked experimental stages. First, a broad comparison of two complementary TFMs and conventional baselines across 15 datasets provides an empirical basis for selecting the model used in the detailed scaling analysis. Second, the selected TFM is evaluated against tuned conventional learners across eight datasets, nine training sizes, and five seeds, with matched training subsamples and fixed held-out test sets. The main contributions are: (i) a controlled, multi-seed investigation of low-data scaling; (ii) a dataset-level analysis of crossover heterogeneity; (iii) a label-permutation negative control; (iv) a multi-dimensional comparison of discrimination, calibration, memory, and inference time; and (v) Tabular-Gauge-Benchmark [11], an open-source evaluation suite that addresses a practical gap in tabular benchmarking. Broad benchmark platforms provide valuable standardized tasks and leaderboard comparisons, but practitioners often need an integrated workflow to trace performance across training-size grids, measure sensitivity to repeated subsamples, and relate predictive quality to calibration and computational cost. Tabular-Gauge brings these analyses together in a configurable Python tool, enabling modellers to evaluate their own datasets and candidate models, identify the regimes in which models are most useful, and assess whether their operational requirements suit deployment. Its novelty lies in this integrated, repeatable workflow for data-regime-aware model assessment.

## II. RELATED WORK

The prior-data fitted network formulation showed how a predictor trained over synthetic task distributions can approximate Bayesian inference for a new task [6]. TabPFN and subsequent versions developed this idea into a practical tabular foundation model for small-data prediction [5]. In these approaches, much of the task-general learning occurs during pretraining, while labelled examples from the target task are supplied as context at prediction time. This differs from conventional supervised learning, in which model parameters are fitted specifically to each downstream dataset.

The TFM design space now includes approaches that use different representations and pretraining strategies. SAP-RPT-1, associated with ConTextTab [7], incorporates column-header information and semantic representations of cell content. This contrasts with table-native approaches that primarily model values and their structural relationships without explicitly using the natural-language meaning of feature names as semantic input. TabICL uses a column-then-row attention design for larger contexts [8], while TabDPT combines retrieval-based in-context learning with self-supervised pretraining on real tabular data [9]. These approaches illustrate the diversity of current TFMs; only TabPFN-v2 and SAP-RPT-1 are included in the Stage-I TFM comparison, and only TabPFN-v2 is carried into the detailed scaling grid.

Benchmarking work has established the importance of broad dataset coverage and standardized protocols. OpenML benchmarking suites provide curated tasks for reproducible comparisons [12], while TabArena offers a living benchmark of models and datasets [10]. Earlier empirical work documents the continuing strength of tree-based learners on typical tabular problems [4]. These resources provide important foundations for broad and standardized model comparisons. However, aggregate leaderboard views alone do not always show how rankings evolve across controlled training sizes, how sensitive results are to repeated training subsamples, or how predictive quality balances calibration and computational cost. Tabular-Gauge-Benchmark complements these efforts by bringing data-regime analysis and multi-dimensional profiling into one configurable workflow.

A separate line of research examines in-context learning and the role of labelled demonstrations supplied to a model [13]. We use label permutation as a negative control for the tabular setting: the features are retained while target labels are shuffled, disrupting the feature-label correspondence that the model should use. This diagnostic is intended to test dependence on the supervised signal in the supplied context.

## III. METHODOLOGY AND EXPERIMENTAL DESIGN

### *A. Research Questions and Two-Stage Design*

The experimental design separates TFM selection from the main low-data scaling analysis. Stage I compares two complementary TFM approaches with conventional learners over a broader dataset set. Stage II then evaluates the empirically selected TFM across a controlled range of labelled training sizes. This sequence avoids assuming in advance that one TFM is representative of the family and provides a transparent basis for the model carried into the central experiment.

### *B. Stage-I Model Comparison and Selection*

Stage I evaluates six models on 15 OpenML-CC18 binary-classification datasets: table-native TabPFN-v2, semantics-aware SAP-RPT-1, XGBoost, LightGBM, CatBoost, and an MLP. The two TFMs were selected to represent complementary ways of using tabular context. TabPFN-v2 processes tabular values and their structure without explicitly encoding the natural-language meaning of feature names as semantic input. SAP-RPT-1, introduced in the ConTextTab research line [7], incorporates column headers and modality-specific semantic representations of cell content. This provides a useful contrast between table-native and schema-/content-aware approaches. It is not, however, a controlled ablation of column-name semantics alone, because the two models also differ in architecture, pretraining data, and implementation.

Within each dataset, models are evaluated on a common held-out test partition and across five seed-level runs. The TFMs are evaluated zero-shot, without task-specific HPO, while conventional baselines undergo model-specific hyperparameter tuning using Optuna [14]. ROC-AUC is the primary discrimination measure; PR-AUC is included because positive-class prevalence varies across datasets. Peak memory and inference time are also recorded. The Stage-I comparison is summarized over the 15 dataset blocks, with seed-level runs averaged within each dataset before paired inference. The TFM carried forward to Stage II is selected on the basis of ROC-AUC evidence, while recognizing that model rankings can differ across metrics and resource measures.

### *C. Stage-II Dataset Selection and Splitting*

To support a deeper and more controlled analysis of data availability, the 15-dataset Stage-I suite is narrowed to eight Stage-II datasets. Selection follows four criteria: binary-classification tasks only; more than 1,000 training observations after an 80/20 stratified split; at least 100 held-out test observations; and no more than one selected dataset per application domain. The resulting tasks span finance, security, software engineering, environmental monitoring, audio, healthcare, text-derived features, and historical data. Table I summarizes the selected datasets and their post-split characteristics.

**TABLE I. STAGE-II DATASETS AND CHARACTERISTICS**

| Dataset (OpenML ID) | Domain | Train / test rows | Features | Positive rate |
| --- | --- | --- | --- | --- |
| Australian (40536) | Finance | 6,702 / 1,676 | 120 | 0.165 |
| Banknote Auth. (1462) | Security | 1,097 / 275 | 4 | 0.445 |
| KC1 (1067) | Software | 1,687 / 422 | 21 | 0.155 |
| Ozone Level (1487) | Environment | 2,027 / 507 | 72 | 0.063 |
| Phoneme (1489) | Audio | 4,323 / 1,081 | 5 | 0.294 |
| Sick (1050) | Healthcare | 3,017 / 755 | 29 | 0.102 |
| Spambase (44) | Text features | 3,680 / 921 | 57 | 0.394 |
| Titanic (40945) | Historical | 1,047 / 262 | 13 | 0.382 |

### *D. Training-Size Grid and Matched Subsampling*

Stage II evaluates nine training-set sizes: $N \in \{25, 50, 100, 200, 300, 500, 750, 1{,}000, \text{full}\}$. The smallest condition represents a strict few-shot setting; intermediate conditions show how performance changes as labelled examples accumulate; and full uses the complete post-split training portion. For each dataset, the 80/20 stratified train-test partition is fixed using random_state = 42. The held-out test set is therefore identical across models, sizes, and seeds.

Five random seeds ($\{0, 1, 2, 3, 4\}$) generate stratified training subsamples without replacement. Within each dataset-seed-size condition, every model receives the same sampled training rows. This creates paired comparisons on both the test observations and the examples supplied for fitting or in-context prediction. The design reduces sensitivity to one favourable small-sample draw. The five seeds vary training subsamples, not test partitions, so they quantify sensitivity to the labelled context rather than uncertainty across independent test-set draws. The full condition is dataset-specific: it ranges from 1,047 training observations for Titanic to 6,702 for Australian, and is not one common $N$ across datasets.

### *E. Model Configurations and Hyperparameter Optimization*

Five models enter each Stage-II condition: TabPFN-v2, XGBoost, LightGBM, CatBoost, and an MLP. TabPFN-v2 is evaluated zero-shot, without task-specific HPO, while the conventional baselines undergo model-specific hyperparameter optimization using Optuna [14]. The exact model configurations, inference settings, checkpoint identifiers, and Optuna sampler, search-space, and trial-budget settings are documented in the Research Evidence folder in the repo. Three-fold stratified cross-validation is used within each dataset-seed-size condition when the available minority-class count permits it. For Sick and Ozone Level at $N = 25$, a single-fit fallback is used because the class counts do not support the planned stratified folds.

This protocol compares a pretrained model used without downstream parameter optimization against conventional learners tuned for the available task-specific training context. The asymmetry is intentional and reflects two practical workflows: using a pretrained model in a zero-shot setting and fitting conventional learners to the labels available for the target task. This distinction should be considered when interpreting the relative performance results.

### *F. Evaluation Metrics and Statistical Analysis*

ROC-AUC on the fixed held-out test set is the primary metric because it summarizes ranking discrimination across classification thresholds. PR-AUC complements ROC-AUC by emphasizing precision and recall, which can be especially informative when positive-class prevalence is low [15]. The benchmark also records Brier score, log-loss, balanced accuracy, expected calibration error with 10 bins (ECE-10), peak memory, and inference time per test row. Brier score, log-loss, and ECE-10 describe probability quality rather than ranking alone; calibration metrics are important because well-ranked predictions are not necessarily well-calibrated [16]. Raw probabilities are evaluated without post-hoc calibration.

TabPFN-v2 is compared with each conventional baseline using paired Wilcoxon signed-rank tests [17]. Holm-Bonferroni correction is applied across the four baseline comparisons within each declared analysis scope [18]. Cliff’s delta is reported as an ordinal effect size [19], and paired percentile bootstrap confidence intervals use 2,000 resamples [20]. A Friedman omnibus test [21] with Nemenyi post-hoc comparisons [22] provides an additional non-parametric comparison across the five Stage-II models.

Each per-size comparison contains 40 paired observations (eight datasets × five seeds), while each per-dataset comparison contains 45 paired size-seed observations. The same datasets and test partitions recur across N; consequently, these are repeated comparisons within the benchmark, not independent replications across a population of tabular tasks. The statistical evidence is interpreted within the specified sampling design. In particular, significance at each N supports paired differences at those sizes.

### *G. Label-Permutation Negative Control*

A label-permutation negative control tests whether TabPFN-v2's few-shot performance depends on the feature-label association present in the context. Feature observations are retained while target labels are permuted, disrupting the original supervised correspondence. If high discrimination persisted after this disruption, the result would raise concern that performance was driven by an artefact unrelated to the intended mapping. The diagnostic is motivated by research on the role of examples in in-context learning [13] and is intended to test dependence on the supervised signal in the supplied context.

### *H. Open-Source Evaluation Suite and Research Evidence*

Tabular-Gauge-Benchmark [11] was developed to address a practical gap between broad leaderboard benchmarking and the questions that arise when selecting a model for a particular data regime and deployment setting. Existing benchmark frameworks provide valuable dataset coverage and standardized model comparisons, but aggregate scores do not necessarily show how rankings evolve as labelled data accumulate, how stable those rankings are across training subsamples, or how predictive quality relates to calibration, memory, and inference time. Tabular-Gauge brings these dimensions into a single configurable Python workflow. It supports matched comparisons across training-size and seed grids, learning-curve and stability analysis, predictive and calibration metrics, peak-memory and inference-time profiling, resource-scaling visualizations, and generated tables and reports. Its contribution is an integrated and repeatable process for examining data efficiency and deployment trade-offs across datasets and candidate models.

By allowing users to specify datasets, candidate models, training-size grids, and random seeds, the suite makes it possible to conduct the same multi-dimensional analysis on a new task rather than relying solely on published full-data scores. A modeller can identify the label regime in which a pretrained model adds value, determine when a conventional learner narrows the gap, measure variation across repeated subsamples, and assess whether calibration, memory use, and latency are acceptable for the intended workflow. Generated plots, tables, and summaries support transparent model comparison, evidence-based selection, and communication of results to technical and non-technical stakeholders. Tabular-Gauge therefore complements broad benchmark platforms with an actionable, data-regime-aware evaluation process. The paper-specific Research Evidence folder in the repo contains the Stage-I and Stage-II run-level outputs, label-permutation results, derived tables, plots, figures, and statistical summaries used to support the reported findings. It serves as the inspectable audit trail for the results presented in this paper; the software, checkpoint, configuration, tuning, and runtime records are described in Section VIII.

## IV. RESULTS

### *A. Stage-I Comparative Results and TFM Selection*

Across the 15-dataset Stage-I benchmark, TabPFN-v2 achieves the highest mean ROC-AUC (0.9120) and mean PR-AUC (0.7716). SAP-RPT-1 records mean ROC-AUC of 0.8906 and mean PR-AUC of 0.7501; the three GBDTs range from 0.8751 to 0.8787 in mean ROC-AUC, and the MLP records 0.8532. Resource profiles differ substantially: TabPFN-v2 has a median peak memory of 930.50 MB and median inference latency of 5.598 ms per test row, compared with 2,693.80 MB and 3.516 ms for SAP-RPT-1. Conventional learners occupy a much lower-latency region. Table II reports predictive means and median resource measurements across the 75 model–dataset–seed records per model.

For the dataset-block comparison with SAP-RPT-1, the mean ROC-AUC difference is +0.0214 in favour of TabPFN-v2; TabPFN-v2 wins on 11 datasets, ties on one, and loses on three. The exact Wilcoxon test gives $p = 0.0031$ and the Holm-adjusted value across the five Stage-I comparator tests is 0.0093. Dataset-block comparisons with the other baselines are also significant after correction. These results support carrying TabPFN-v2 into Stage II on the basis of ROC-AUC under this benchmark, not universal superiority across every metric or deployment requirement.

**TABLE II. STAGE-I PERFORMANCE AND RESOURCE SUMMARY**

| Model | Mean ROC-AUC | Mean PR-AUC | Median peak memory (MB) | Median inference (ms/row) |
| --- | --- | --- | --- | --- |
| TabPFN-v2 | 0.9120 | 0.7716 | 930.50 | 5.5981 |
| SAP-RPT-1 | 0.8906 | 0.7501 | 2,693.80 | 3.5163 |
| XGBoost | 0.8765 | 0.7359 | 217.09 | 0.0310 |
| LightGBM | 0.8751 | 0.7332 | 216.59 | 0.0177 |
| CatBoost | 0.8787 | 0.7396 | 170.68 | 0.0155 |
| MLP | 0.8532 | 0.6961 | 171.85 | 0.0117 |

### *B. Few-Shot Advantage and Convergence With Increasing Training Size*

TabPFN-v2 records the highest mean ROC-AUC at each of the nine Stage-II training sizes. Table III gives the mean score for TabPFN-v2, the strongest conventional baseline at each size, their difference, the Holm-adjusted p-value, and Cliff’s delta. Fig. 1 plots the learning curves averaged over eight datasets and five seeds. At $N = 25$, TabPFN-v2 achieves 0.8469 mean ROC-AUC compared with 0.8123 for the strongest baseline, a difference of 0.0346. The margin is 0.0230 at $N = 50$ and 0.0129 at $N = 100$. At larger settings, the gap is 0.0072 at $N = 1,000$ and 0.0087 at full training size. Overall, the aggregate predictive gap narrows by approximately 74.8% from the smallest to the full-data condition.

The aggregate gap therefore contracts overall as more labelled examples become available, although the trajectory is not strictly monotonic at every adjacent size: the difference increases slightly from 0.0129 at $N = 100$ to 0.0134 at $N = 200$. From $N = 25$ to each dataset’s full training size, mean ROC-AUC rises by 0.1070 for TabPFN-v2, compared with 0.2930 for XGBoost, 0.2641 for LightGBM, 0.1329 for CatBoost, and 0.1536 for the MLP. The larger gains for conventional learners show that they benefit more from additional task-specific labels and narrow the aggregate gap. TabPFN-v2 nevertheless retains a mean lead of 0.0087 at full N. These results support the central scaling hypothesis at the aggregate level, while not implying a monotonic decrease at every step.

**TABLE III. STAGE-II ROC-AUC BY TRAINING SIZE**

| N | TabPFN-v2 AUC | Best baseline AUC | Delta AUC | Holm-adjusted p | Cliff’s δ |
| --- | --- | --- | --- | --- | --- |
| 25 | 0.8469 | 0.8123 | 0.0346 | $2.14 \times 10^{-3}$ | +0.40 |
| 50 | 0.8610 | 0.8380 | 0.0230 | $3.55 \times 10^{-4}$ | +0.65 |
| 100 | 0.8915 | 0.8785 | 0.0129 | $5.83 \times 10^{-3}$ | +0.55 |
| 200 | 0.9160 | 0.9026 | 0.0134 | $2.23 \times 10^{-5}$ | +0.70 |
| 300 | 0.9184 | 0.9083 | 0.0100 | $7.91 \times 10^{-5}$ | +0.72 |
| 500 | 0.9291 | 0.9200 | 0.0091 | $1.85 \times 10^{-5}$ | +0.70 |
| 750 | 0.9353 | 0.9269 | 0.0084 | $7.91 \times 10^{-5}$ | +0.65 |
| 1,000 | 0.9392 | 0.9320 | 0.0072 | $5.03 \times 10^{-5}$ | +0.78 |
| Full | 0.9539 | 0.9452 | 0.0087 | $2.14 \times 10^{-3}$ | +0.57 |

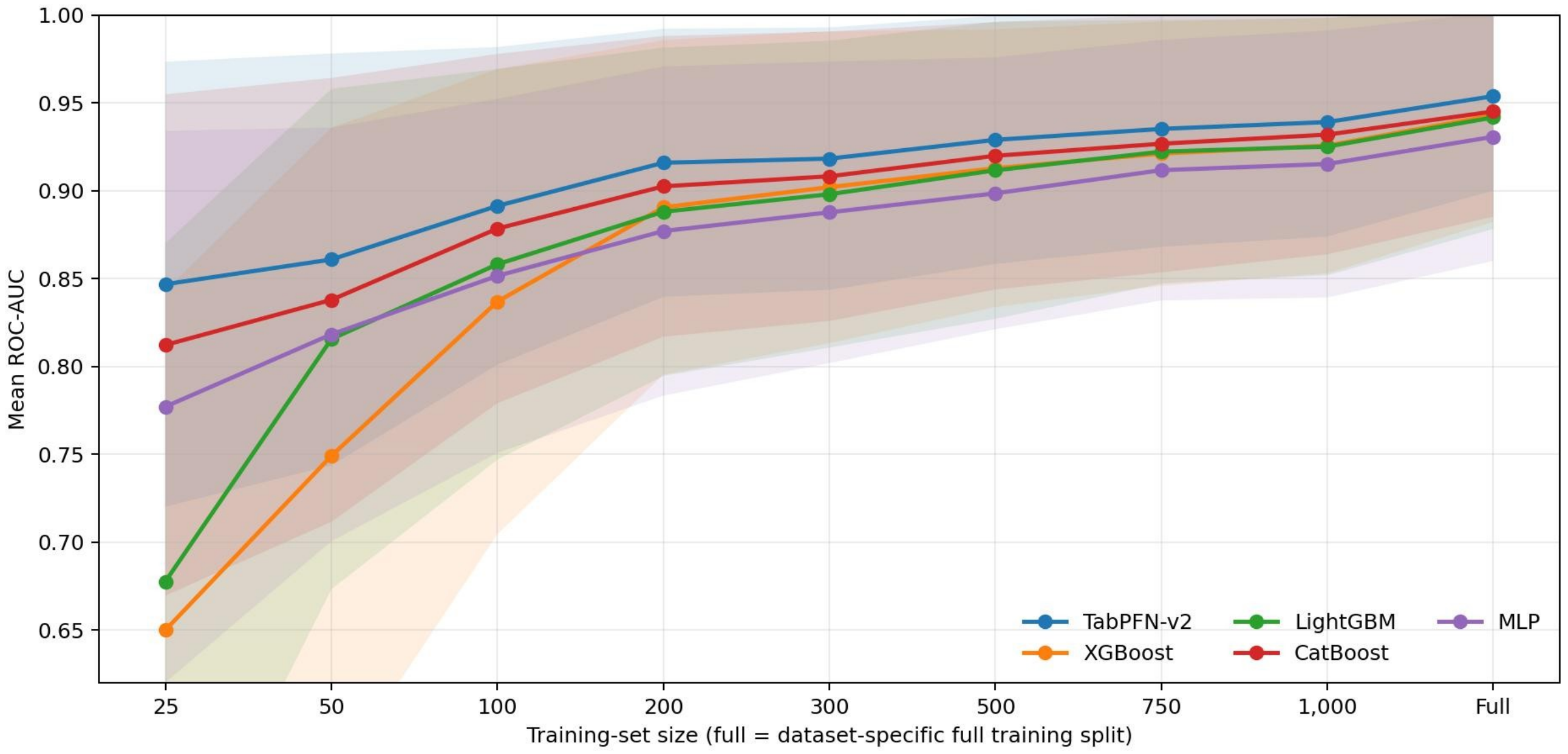

Fig. 1. Mean ROC-AUC by training-set size, averaged over eight datasets and five seeds. Shaded bands show the standard deviation across the evaluated dataset–seed conditions.

At each N, paired Wilcoxon tests compare TabPFN-v2 with each conventional baseline using 40 matched dataset-seed observations. All four comparisons remain significant after Holm-Bonferroni correction, and Cliff’s delta is positive at every size (+0.40 to +0.78). This supports a repeated aggregate advantage within the benchmark. Across the evaluated range, the aggregate gap narrows overall as training size increases, with small intermediate fluctuations.

### *C. Dataset-Level Crossover Heterogeneity*

Aggregate learning curves can conceal substantial differences between tasks. We define the crossover size $N^*$ as the first evaluated training size at which the best-performing GBDT reaches or exceeds TabPFN-v2’s mean ROC-AUC for that dataset, after averaging the five seeds. Table IV reports the best GBDT at full training size, the full-N difference (TabPFN-v2 minus the best GBDT), and the first observed crossover. Negative full-N differences indicate that the GBDT has the higher score.

The best GBDT reaches or exceeds TabPFN-v2 at N = 25 for Sick, at N = 750 for Banknote Authentication, and at the full training size for Australian. No crossover is observed within the evaluated range for KC1, Ozone Level, Phoneme, Spambase, or Titanic. A crossover not observed by the largest evaluated size is right-censored by the experimental grid; it does not imply that a later crossover cannot occur. These results show that the point at which a conventional learner catches up is dataset-dependent, rather than governed by a single sample-size threshold.

**TABLE IV. DATASET-LEVEL CROSSOVER ANALYSIS**

| Dataset | Best GBDT at full N (AUC) | Delta AUC at full N | First crossover N* |
| --- | --- | --- | --- |
| Australian | XGBoost (0.8881) | −0.0197 | Full |
| Banknote Auth. | LightGBM (1.0000) | +0.0000 | 750 |
| KC1 | CatBoost (0.8271) | +0.0386 | Not observed |
| Ozone Level | CatBoost (0.9306) | +0.0150 | Not observed |
| Phoneme | CatBoost (0.9516) | +0.0165 | Not observed |
| Sick | CatBoost (0.9998) | +0.0001 | 25 |
| Spambase | LightGBM (0.9872) | +0.0039 | Not observed |
| Titanic | LightGBM (0.9868) | +0.0059 | Not observed |

### *D. Label-Permutation Ablation*

When target labels are permuted while the feature observations are retained, TabPFN-v2 mean ROC-AUC falls from 0.9219 in the clean condition to 0.5202 after shuffling, close to chance, with a mean paired difference of 0.4017. The result shows that the high unshuffled performance is not maintained after the supervised correspondence is disrupted. In combination with the repeated matched-subsample comparisons, this supports the interpretation that TabPFN-v2 uses informative feature-label associations in the small labelled context, consistent with useful in-context learning. The ablation is included to test whether few-shot performance depends on the supervised signal available through the labelled context.

### *E. Calibration and Operational Cost*

The predictive results are only one part of the comparison. Fig. 2 shows median peak memory and median per-row inference time as training context grows. TabPFN-v2 avoids task-specific HPO through zero-shot prediction, but zero-shot use should not be confused with low-latency inference. Its peak memory is consistently above the GBDT baselines and remains around the gigabyte scale. At full context, its memory requirement is approximately 13 times that of the smallest conventional baseline. Per-row inference time increases by approximately seven-fold from N = 25 to the full condition, whereas the GBDT and MLP curves remain in a much lower-latency region and are comparatively stable.

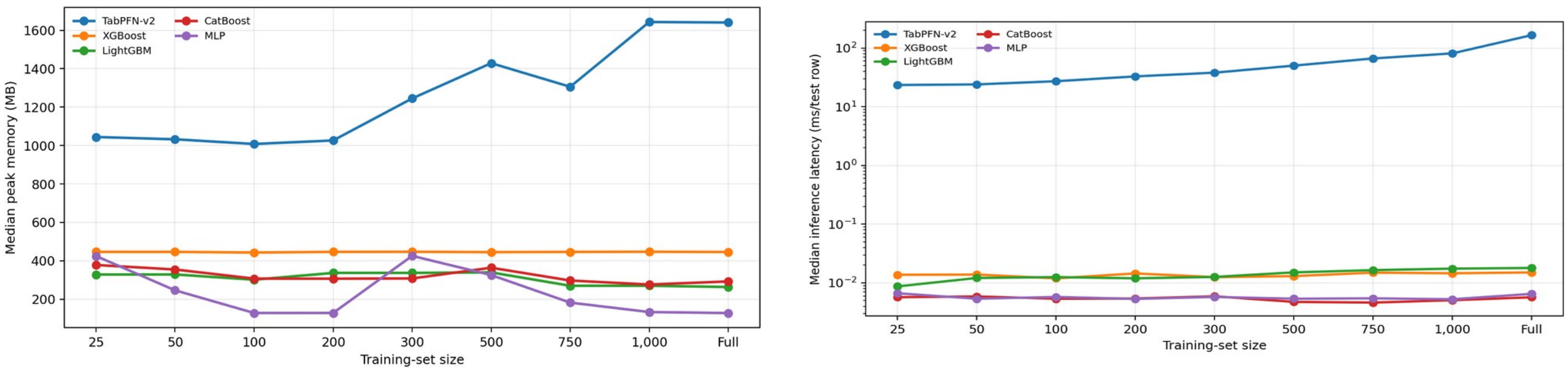

Fig. 2. Resource scaling with training context: (a) median peak memory; (b) median inference latency per test row. Values are medians across dataset–seed records at each size.

Fig. 3 places mean ROC-AUC against inference time for each model-training-size condition. Conventional learners occupy the low-inference-cost region, while TabPFN-v2 provides higher aggregate ROC-AUC at substantially greater inference cost. The Pareto frontier therefore represents different operating points rather than a single preferred model. The appropriate point depends on the workload, response-time constraints, available memory, and value assigned to incremental discrimination.

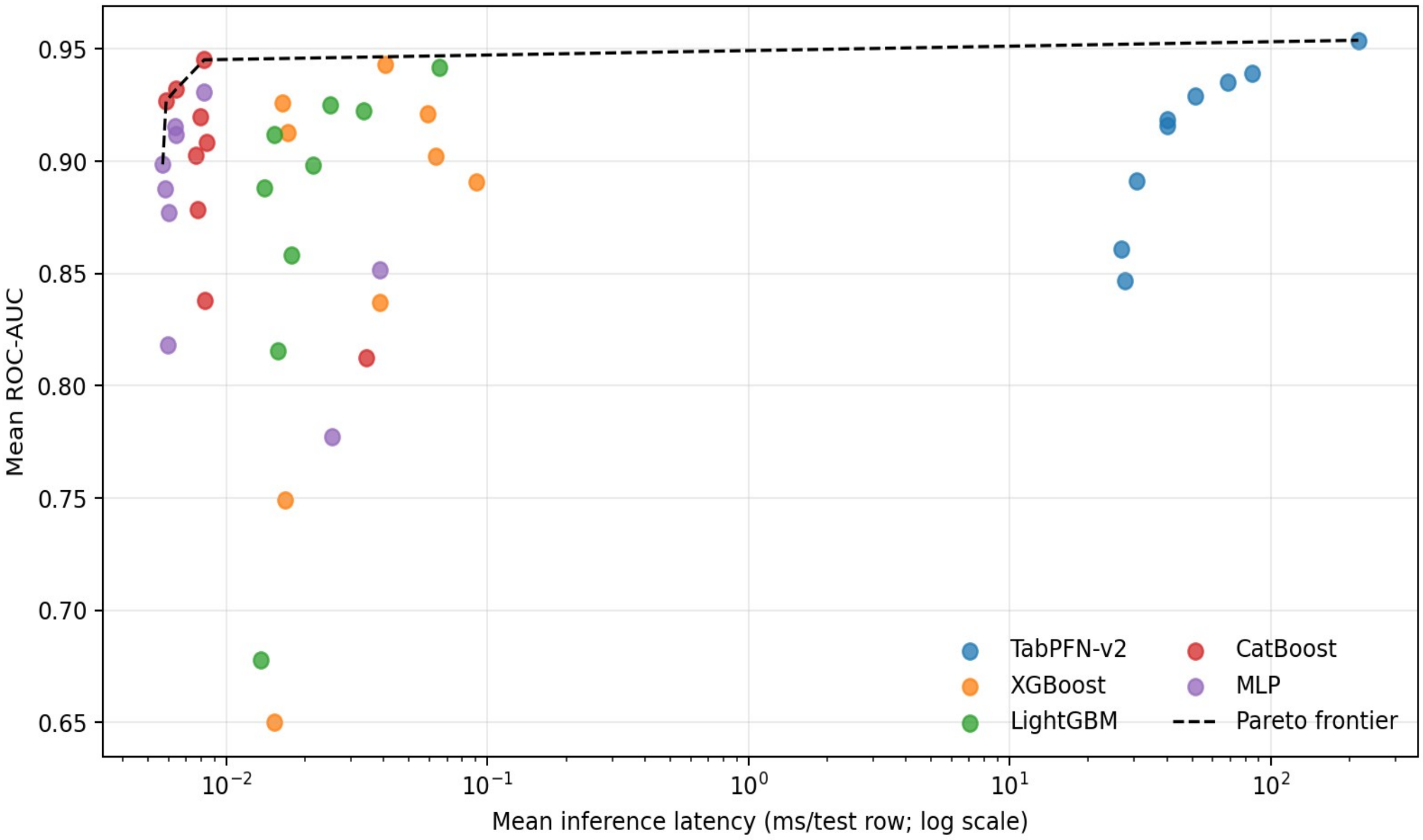

Fig. 3. Mean ROC-AUC versus mean inference latency per test row for each model–training-size condition. The Pareto frontier identifies non-dominated aggregate operating points.

Calibration further qualifies the ranking results. Table V reports mean ECE-10 at four representative training sizes. At $N = 25$, XGBoost has the lowest mean ECE-10, while TabPFN-v2 records a higher value. From $N = 50$ onward, TabPFN-v2 has the lowest mean ECE-10 among the five evaluated models, decreasing further at full training size. These values are calculated from raw probabilities without post-hoc calibration. The results show that calibration rankings depend on the training-size condition and should be assessed independently of discrimination performance.

**TABLE V. MEAN ECE-10 BY TRAINING SIZE**

| N | TabPFN-v2 | XGBoost | LightGBM | CatBoost | MLP |
| --- | --- | --- | --- | --- | --- |
| 25 | 0.0568 | 0.0467 | 0.0767 | 0.1153 | 0.1241 |
| 100 | 0.0313 | 0.0486 | 0.0864 | 0.0721 | 0.0756 |
| 500 | 0.0210 | 0.0319 | 0.0452 | 0.0332 | 0.0558 |
| Full | 0.0168 | 0.0233 | 0.0312 | 0.0203 | 0.0438 |

## V. DISCUSSION AND PRACTITIONER IMPLICATIONS

### *A. Interpreting the Low-Data Advantage*

The results support the hypothesis that the relative predictive value of a pretrained tabular model is greatest when labelled data are scarce. At $N = 25$, TabPFN-v2 leads the strongest conventional baseline by 0.0346 ROC-AUC; by full training size, the margin is 0.0087. This represents an approximately 74.8% contraction in the aggregate predictive gap. Conventional learners improve more rapidly as additional task-specific labels become available, so the aggregate gap narrows overall. The multi-seed paired design shows that the measured advantage is not confined to one small-sample draw, and the label-permutation control shows that predictions depend on the feature-label association supplied in context. Together, these findings highlight the practical relevance of in-context prior information when labelled data are scarce.

The aggregate pattern does not yield a universal sample-size rule. The best GBDT reaches or exceeds TabPFN-v2 at $N = 25$ on Sick, at $N = 750$ on Banknote Authentication, and only at the full training size on Australian; no crossover is observed within the evaluated range on four other datasets. Dataset structure therefore matters alongside $N$. Statistical significance within the benchmark should also be distinguished from application-level importance: an AUC difference can be statistically reliable yet have different consequences depending on the decision threshold, class prevalence, and cost of errors in a specific application.

### *B. Why Multi-Dimensional Evaluation Matters*

The results demonstrate why a single ROC-AUC leaderboard is insufficient for model selection. TabPFN-v2 leads Stage-I mean ROC-AUC and PR-AUC, but SAP-RPT-1 has a distinct resource profile. In Stage II, TabPFN-v2 leads aggregate ROC-AUC at each size, while calibration rankings vary with training size. Conventional baselines provide substantially higher inference throughput, whereas TabPFN-v2 avoids task-specific HPO. These are different properties of a predictive system, not contradictory findings. The best choice depends on whether an application prioritizes discrimination with few labels, well-calibrated probabilities, low memory use, or high-volume scoring.

For an offline screening workflow with scarce labels, a TFM may be attractive when predictive discrimination is the primary objective and inference resources are available. For a high-throughput online service, a tuned GBDT may be preferable because of its much lower per-row latency. When predicted probabilities drive decisions, calibration should be assessed independently and improved if necessary; for imbalanced tasks, PR-AUC should be considered alongside ROC-AUC. These implications are conditional guidance, not universal prescriptions. Model selection should be validated on the target dataset and target hardware.

### *C. Contribution and Use of Tabular-Gauge-Benchmark*

Tabular-Gauge-Benchmark [11] is the open-source evaluation suite developed to make data-regime-aware, multi-dimensional tabular model assessment practical and repeatable. Broad benchmark platforms are valuable for standardized datasets and comparative leaderboards, but practitioners often need more than a single aggregate score to decide which model to use: they need to understand how performance changes as labels accumulate, whether conclusions are stable across training subsamples, and what calibration, memory, and inference costs accompany each operating point. Tabular-Gauge addresses this need by integrating configurable data-efficiency analysis, repeated-run assessment, predictive evaluation, calibration, computational profiling, and report generation into one workflow. The suite’s methodological novelty lies in bringing these complementary analyses together so that the central question—where and under what constraints a model is useful—can be examined systematically rather than inferred from one score or one training-size comparison.

Researchers and practitioners can use the suite on their own datasets and candidate models by configuring training-size conditions and random seeds, executing matched comparisons, and inspecting learning curves, run-to-run stability, calibration behaviour, and resource scaling. This helps identify whether a model’s low-data advantage persists, when another learner catches up as labels increase, how sensitive results are to the sampled training context, and whether the predictive difference justifies the operational cost. For modellers, the workflow provides a consistent way to compare candidate approaches and generate inspectable evidence; for practitioners, it supports decisions that account for label availability, probability quality, memory limits, and response-time requirements. In this way, Tabular-Gauge complements broad tabular benchmarks with an actionable evaluation process that links data efficiency to deployment suitability.

## VI. LIMITATIONS

The findings are bounded by the evaluated models and tasks. Stage I compares two TFMs on 15 binary-classification datasets, while Stage II carries only TabPFN-v2 into the detailed scaling grid on eight OpenML-CC18 tasks. Multiclass classification, regression, distribution shift, and hybrid systems are outside scope. The dataset-selection rules reduce repeated representation of application domains but do not create a representative sample of all tabular problems.

Each dataset uses one fixed train-test split; the five seeds vary training subsamples rather than the held-out test partition. Variability across alternative test splits is therefore unmeasured. The zero-shot use of TabPFN-v2 and task-specific HPO of conventional baselines reflect distinct practical workflows. This intentional asymmetry should be considered when interpreting their relative performance, and a different HPO budget or search space could affect baseline results. Full training sizes also differ across datasets, so the full-size aggregate combines dataset-specific maxima rather than one shared N. The crossover estimates should consequently be interpreted as descriptive summaries of the evaluated grid.

Calibration is evaluated using raw model probabilities, without post-hoc calibration. The reported values therefore describe the models’ native probability outputs under the evaluated protocol; alternative calibration procedures were not compared.

Finally, memory and timing are hardware- and software-dependent. Processor and accelerator specifications, available memory, numerical libraries, drivers, parallelism, batch size, and system load can change absolute resource measurements. The values reported here should not be treated as portable deployment requirements or compared uncritically with measurements from different environments. Because the models were profiled under a shared setup, relative comparisons within this study are more informative than the absolute figures. Practitioners should repeat resource profiling on the target hardware and under the intended workload before deployment.

## VII. CONCLUSION

This two-stage benchmark examines how the relative predictive value of tabular foundation models changes as task-specific labelled data increase. TabPFN-v2 achieves the highest mean ROC-AUC at each of the nine Stage-II training sizes, with its largest margin over the strongest conventional baseline at $N = 25$ (0.0346), narrowing overall to 0.0087 at full training size. This corresponds to an approximately 74.8% contraction in the aggregate predictive gap. Conventional learners improve more rapidly as additional labels become available. The multi-seed paired comparisons support the per-size differences, while the label-permutation control supports dependence on informative feature-label associations in the supplied context. Dataset-level crossover heterogeneity, calibration results, and resource measurements show that there is no universal winner or sample-size threshold. Alongside these empirical findings, Tabular-Gauge-Benchmark provides a configurable workflow that brings learning-curve analysis, stability, calibration, and memory/latency profiling together. It helps modellers and practitioners evaluate candidate models across data regimes, understand their operational trade-offs, and make choices suited to their datasets and deployment constraints.

## VIII. DATA AND CODE AVAILABILITY

The open-source Tabular-Gauge-Benchmark evaluation suite is described in [11]. The Research Evidence folder in the repo contains the paper-specific Stage-I and Stage-II run-level outputs, label-permutation results, figures, plots, derived tables, and statistical summaries. It also documents the package and library versions, model checkpoints and identifiers used, model and inference configuration settings, Optuna sampler, search spaces and trial configurations, preprocessing details, dataset and split metadata, and hardware/runtime specifications. These materials are provided for author inspection and to support reproducibility of the reported experiments.